\pdfoutput=1
\documentclass[10pt,twocolumn,letterpaper]{article}
\usepackage[T1]{fontenc}

\usepackage[pagenumbers]{cvpr}
\usepackage{microtype}
\usepackage{graphicx}
\usepackage{booktabs}
\usepackage{colortbl}
\usepackage{multirow}
\usepackage{array}
\usepackage{tabularx}
\usepackage{makecell}
\usepackage{amsmath,amssymb}
\usepackage{xspace}
\usepackage{pifont}
\usepackage{url}
\usepackage[most]{tcolorbox}

\definecolor{cvprblue}{rgb}{0.21,0.49,0.74}
\definecolor{oursgreen}{RGB}{34,139,106}
\definecolor{lightgreen}{RGB}{233,245,240}
\definecolor{lightorange}{RGB}{251,240,226}
\definecolor{lightblue}{RGB}{234,242,248}
\definecolor{revred}{RGB}{210,20,20}

\usepackage[pagebackref,breaklinks,colorlinks,allcolors=cvprblue]{hyperref}

\def\paperID{10117}
\def\confName{CVPR}
\def\confYear{2028}

\newcommand{\videoprr}{VideoPRR\xspace}
\newcommand{\videoprrsft}{VideoPRR-SFT\xspace}
\newcommand{\videoprrgrpo}{VideoPRR-GRPO\xspace}
\newcommand{\fixed}{\textsc{Fixed}\xspace}
\newcommand{\rmix}{\textsc{R-Mix}\xspace}
\newcommand{\best}[1]{\textbf{#1}}
\newcommand{\second}[1]{\underline{#1}}
\newcommand{\closed}[1]{\textcolor{gray}{#1}}

\newcommand{\findingbox}[2]{%
  \vspace{0.2em}
  \begin{tcolorbox}[
    colback=lightblue,
    colframe=cvprblue,
    arc=2pt,
    boxsep=2pt,
    left=5pt, right=5pt,
    top=2pt, bottom=2pt,
    boxrule=0.6pt,
    drop shadow={opacity=0.25},
    enhanced jigsaw
  ]
  \textbf{\textit{Finding #1:}} #2%
  \end{tcolorbox}
  \vspace{0.15em}
}

\newcolumntype{Y}{>{\centering\arraybackslash}X}
\title{Revisiting the Necessity of Serial {Rubric Evaluation} for Generative Video Reward Models}
\author{
Yuan-Ming Li$^{1}$
\quad Xinyu Li$^{1}$
\quad Yu-Ming Tang$^{2}$
\quad Zehan Wang$^{3}$
\quad Bowen Ping$^{4}$\\
Wei-Jin Huang$^{1}$
\quad Kun-Yu Lin$^{5}$
\quad Wei-Shi Zheng$^{1}$\\[0.5em]
$^{1}$Sun Yat-sen University
\quad $^{2}$DeepCybo
\quad $^{3}$Zhejiang University\\
$^{4}$Xi'an Jiaotong University
\quad $^{5}$Nanyang Technological University
}

\begin{document}
\maketitle

\begin{abstract}
Rather than proposing a new method, this paper revisits a basic design choice in generative video reward modeling: must multiple {evaluation rubrics} be reasoned about and scored serially within a single autoregressive chain? In human evaluation, {annotators draw on shared visual evidence in the video while scoring each rubric independently, rather than conditioning one
rubric's score on another's}. Using a controlled testbed, we probe serial dependence via order permutations,
single-score edits in the model's own rollouts, and matched structured-CoT
fixed- versus all-order training. We find that reordering rubrics alters
predictions; editing an earlier score shifts later judgments under free
decoding; and even training across all rubric orders fails to remove.
These findings motivate sharing perceptual evidence and parameters while
isolating generated reasoning histories. We operationalize this principle
through Parallel Rubric Reasoning as \videoprr, which gives each rubric an
isolated branch atop one shared model, trained via rubric-isolated SFT and joint group-relative policy optimization, and served with shared visual encoding and prefix KV reuse. Extensive experiments show that \videoprr outperforms its serial baseline, surpasses all open-weight video reward models on in-domain and out-of-domain benchmarks, and delivers higher serving throughput. Code and model will be available at \url{https://github.com/Lyman-Smoker/VideoPRR}.
\end{abstract}

\section{Introduction}
\label{sec:intro}

Given a generated video, video reward models assess complementary evaluation rubrics (\eg visual quality and text--video alignment), and provides dense feedback for candidate selection, and generator optimization. 
While earlier judges regress scalar scores~\cite{wu2023dover,he2024videoscore,li2025videoreward},
recent MLLM-based generative video reward models (VideoGRMs) generate rationales and scores in one serial CoT autoregressively for interpretable rewards~\cite{videoscore2,unifiedreward,unifiedrewardthink}. 

\begin{figure*}[t]
  \centering
  \includegraphics[width=\textwidth]{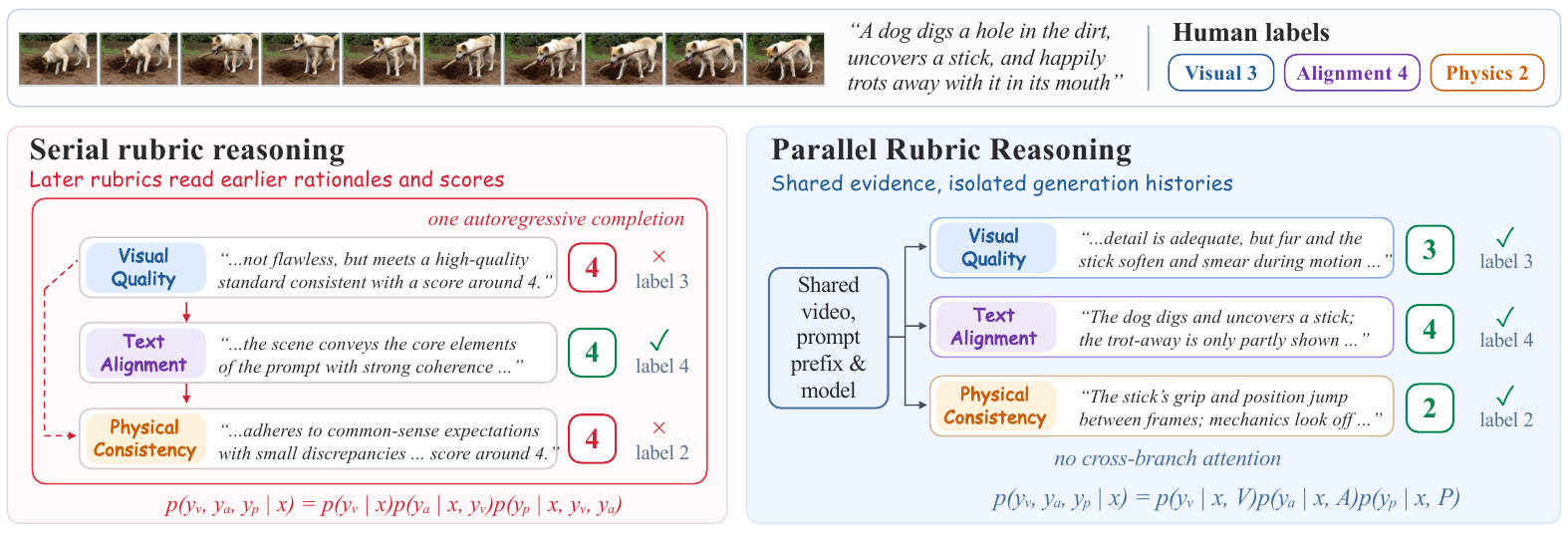}
  \vspace{-0.3cm}
  \caption{\textbf{Serial versus Parallel Rubric Reasoning}. \emph{Left:} Serial evaluation lets later
  rubrics read earlier generated rationales and scores, so an early error can carry over to a
  later rubric. \emph{Right:} \videoprr preserves shared video
  evidence and model parameters but gives each rubric an isolated generation
  history, so each judgment rests on its own reading of the video.}
  \label{fig:teaser}
\end{figure*}

However, bundling all evaluation rubrics into a single autoregressive chain conflicts with the principle of independent multi-rubric assessment. In human annotation workflows, annotators watch a video and independently analyze and score it along distinct rubrics. By contrast, serial CoT reasoning conditions judgments for later rubrics on previously sampled rationales and scores, allowing early errors to bias subsequent assessments. Sequential decoding also limits throughput in practical deployment. This mismatch between current VideoGRMs, human evaluation practices, and deployment requirements motivates us to ponder a question: \textbf{\emph{Must the VideoGRMs score rubrics serially within a single chain, or can they reason independently about each rubric from shared visual evidence?}}

To study this question, we first conduct three diagnostic probes on a controlled testbed \cite{videoscore2}:
(1) permuting rubric orders on the released checkpoint, (2) editing single scores in
its own rollouts under free decoding, and (3) comparing matched structured-CoT
fixed- versus all-order training. Together, they show genuine cross-rubric
dependence: (i) permuting rubrics alters scores on 86.2\% of videos with drift
growing along the chain; (ii) editing an earlier score shifts downstream judgments
and sharply drops target accuracy; and (iii) training across all rubric orders still fails to restore robustness over its matched fixed-order control---downstream answer propagation stays undiminished,
cross-order variation even worsens.

This motivates a simple principle: share perceptual evidence and parameters,
but isolate the reasoning trajectories across disdinct rubrics. Following this \emph{Parallel Rubric
Reasoning} paradigm, we introduce \textbf{\videoprr} (Fig.~\ref{fig:teaser}),
which gives each rubric an isolated autoregressive branch atop one shared
multimodal model, trains the shared policy via rubric-isolated SFT and joint group-relative policy optimization~\cite{shao2024deepseekmath}, and serves all branches with shared visual encoding and paged-prefix KV reuse.

Extensive experiments show gains in both accuracy and serving efficiency.
{Across both SFT and RL stages on Qwen2.5-VL-7B~\cite{bai2025qwen25vl}, \videoprr consistently outperforms other training recipes. Compared with the direct open-source baseline, VideoScore2\cite{videoscore2}, \videoprrgrpo surpassing it by $+5.58$ in-domain Accuracy and $+4.12$ OOD Average score. Scaling to Qwen3.5-9B~\cite{qwen35} further reaches $52.20$ in-domain Accuracy ($+7.85$ over the best baseline) and $58.56$ OOD Average, surpassing all open-weight video reward models. Meanwhile, shared-prefix serving raises throughput from 1.711 to 2.915 videos/s ($+70.4\%$) at 16 in-flight videos, exceeding optimized VideoScore2 across 1--16 in-flight videos while cutting p50 latency by $4.0$ times.}

In summary, our contributions are threefold:
\begin{itemize}
    \item We propose to revisit the technical inertia, serial rubric evaluation in generative video reward Models.
    \item Through order permutations, rollout score interventions, and matched
    fixed- versus all-order training, we show that earlier rubric outputs bias
    later judgments in serial CoT and that even all-order training fails to
    remove downstream propagation or restore cross-order robustness.
    \item We propose \videoprr, a simple yet effective VideoGRM training and deployment design principle that shares perceptual evidence and parameters while isolating the reasoning trajectories across distinct rubrics, without sacrificing the throughput.
\end{itemize}

\section{Related Work}
\label{sec:related}

\noindent{\textbf{Video reward models.}}
Video reward models have evolved from discriminative regressors to
reasoning-driven generative judges. Early evaluators regress scalar quality or preference scores via MSE or Bradley-Terry losses~\cite{wu2023dover,xu2023imagereward,he2024videoscore,kou2024t2vqa,li2025videoreward}, while later models predict discrete rating tokens or score distributions~\cite{wu2024qalign,you2025deqa,xu2024visionreward,unifiedreward} or distill rewards from latent generative and self-supervised features~\cite{mi2026prfl,wu2026prism,cheng2026rewardlightning,shekhar2026gtsvj}, staying opaque and prone to shortcut learning without explicit rationales~\cite{videoscore2,wang2026descore}. 
Recent generative judges adopt SFT-then-RL training via GRPO~\cite{shao2024deepseekmath} to generate CoT before scoring~\cite{li2025qinsight,unifiedrewardthink,videoscore2}, adding
attribution, visual memory, physical or scene-graph grounding, and rubric
rewards~\cite{liu2025aigvemacs,qsave,vrthinker,kim2026sgpvr,bansal2025videophy2,ku2026phyprobe,rewardverse}.
While DeScore~\cite{wang2026descore} decouples CoT from scalar regression, {multi-rubric} judges still score rubrics serially in one chain~\cite{videoscore2,liu2025aigvemacs,qsave}.
In this work, we revisit the technical inertia of serial CoT in video reward models, show that it is not necessary for {multi-rubric} evaluation, and propose a simple principle: share perceptual evidence and parameters, but isolate reasoning trajectories across various rubrics.

\smallskip
\noindent{\textbf{Parallel reasoning in LLM/VLMs.}}
Conventional LLM/VLMs rely on strict next-token prediction~\cite{vaswani2017attention}, where latency grows linearly with length and conditioning on preceding tokens causes error accumulation~\cite{bengio2015scheduled} and spurious coupling across independent sub-tasks.
Recent studies relax serial decoding along three lines: (i) token- or block-parallel decoders, such as masked diffusion in the LLaDA family~\cite{nie2025llada,zhu2025llada15,you2025lladav,bie2025llada2} and parallel box prediction in LocateAnything~\cite{wang2026locateanything}; (ii) System-One decision models (Jev~\cite{almeida2026jev}, Visual Jev~\cite{yu2026visualjev}, VideoJev~\cite{zhu2026videojev}) that score options or queries in parallel over a shared prefix without text generation; and (iii) multi-branch parallel thinking in LLMs~\cite{ning2024sot,liu2024apar,yang2025multiverse,wen2026parathinker,zheng2026parallelr1} and VLMs~\cite{hu2026pointthinker,xu2026visualparathinker} that spawns concurrent reasoning paths and merges them into one answer. 
To the best of our knowledge, we are the first to explore parallel reasoning in generative video reward models, isolating rubrics into merge-free CoT branches atop one shared model (\videoprrgrpo) to prevent cross-rubric interference while retaining shared visual representations.

\begin{figure*}[t]
    \centering
    \includegraphics[width=0.9\textwidth]{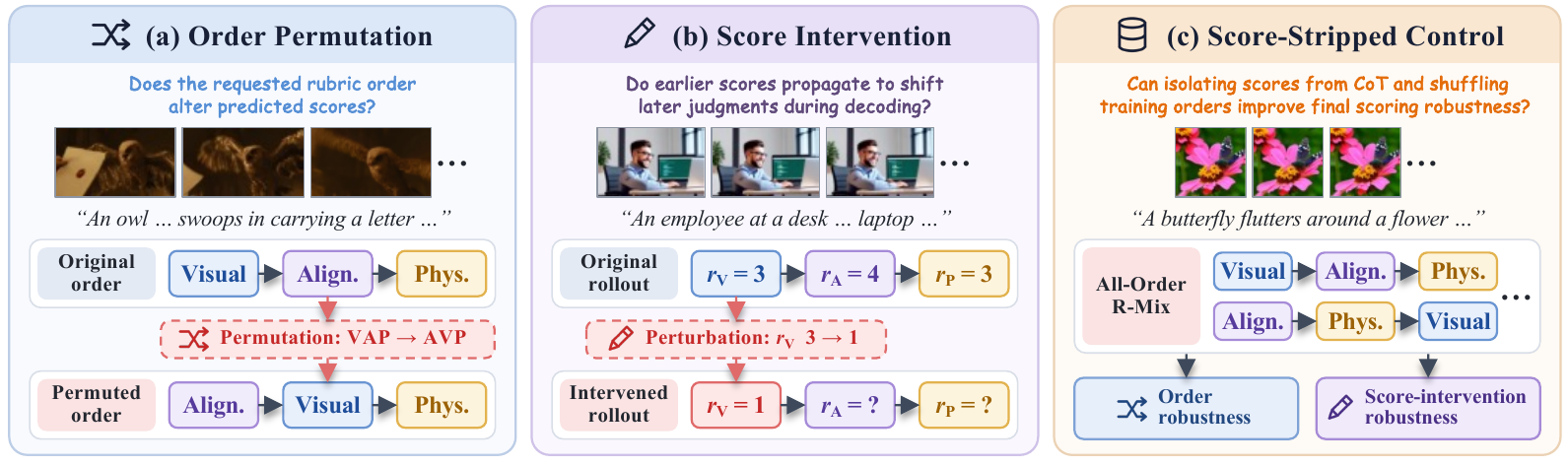}
    \caption{\textbf{Diagnostic probes for serial rubric reasoning}
    (Sec.~\ref{sec:diagnosis-probes}).
    (a)~\emph{Order Permutation} holds the video, prompt, and {rubric definitions}
    fixed while permuting the requested order
    (\eg, $\mathit{VAP}\!\rightarrow\!\mathit{AVP}$) to measure cross-order
    score drift (Tab.~\ref{tab:order-drift}).
    (b)~\emph{Score Intervention} perturbs an earlier rubric score in the
    model's own rollout (\eg, $r_V$: $3\!\rightarrow\!1$) and resumes greedy
    decoding to measure downstream propagation onto $r_A$ and $r_P$
    (Tab.~\ref{tab:free}).
    (c)~\emph{Score-Stripped Control} compares matched structured-CoT fixed-order
    training against shuffling rubric
    orders across all permutations (all-order \rmix) to test order and
    score-intervention robustness; even all-order training fails to remove
    serial dependence (Tab.~\ref{tab:order-free}).}
    \label{fig:probes}
\end{figure*}

\section{Diagnosing Serial Rubric Reasoning}
\label{sec:diagnosis}

In this section, we ask whether reasoning over all video evaluation rubrics
within a {single serial CoT} is necessary---\ie, whether rubric order is merely
a formatting choice or creates a measurable dependency between judgments. We
first formalize generative video reward models (VideoGRMs) and our controlled
testbed~\cite{videoscore2} (Sec.~\ref{sec:diagnosis-testbed}), then examine
whether order alters judgments and whether serial conditioning induces
cross-rubric dependence through order permutation, free-continuation
intervention, and a matched all-order training control
(Sec.~\ref{sec:diagnosis-probes}; Fig.~\ref{fig:probes}).

\subsection{Formulation and Controlled Testbed}
\label{sec:diagnosis-testbed}

\noindent{\textbf{Formulation}}.
Given a video--prompt input $x$ and {$K=|\mathcal{R}|$ evaluation rubrics
$\mathcal{R}$}, a reward model produces an output {$y_r$} containing a rationale
and score {$s_r$ for each rubric $r\in\mathcal{R}$}. Existing MLLM-based judges---whether
trained~\cite{videoscore2,liu2025aigvemacs,unifiedrewardthink,unifiedreward,qsave}
or prompted---commonly reason about and score all {rubrics} sequentially in a
single serial CoT along a {rubric permutation $\pi=(r_1,\dots,r_K)$}, factorizing the
joint distribution as
\begin{equation}
{p\big(y_{r_1},\dots,y_{r_K}\mid x,\pi\big)
=\prod_{k=1}^{K} p\big(y_{r_k}\mid x,\pi,y_{r_{<k}}\big)},
\label{eq:serial}
\end{equation}
where {$y_{r_{<k}}=(y_{r_1},\dots,y_{r_{k-1}})$} denotes the rationales and scores
already generated for preceding {rubrics}.

This formulation raises two concerns: first, conditioning on {$y_{r_{<k}}$} turns
an arbitrary {rubric order} $\pi$ into a directed dependency, risking order sensitivity,
{cross-rubric} shortcuts, and downstream error propagation; second, sequential
decoding grows per-video latency and context linearly with $K$ and prevents
{cross-rubric} parallelism (Secs.~\ref{sec:serving-method}
and~\ref{sec:serving-exp}). Below we test the former---whether {$y_{r_{<k}}$} is
merely benign formatting or creates genuine cross-rubric dependence.

\noindent{\textbf{Controlled testbed}}.
To analyze the properties of existing VideoGRMs and fairly compare different
training designs, we adopt the VideoScore2 project~\cite{videoscore2}---whose
data, code, and checkpoint are all public---as our controlled testbed. For video
evaluation, the official method assesses {three evaluation rubrics
$\mathcal{R}=\{V,A,P\}$---visual quality ($V$), text--video alignment ($A$), and
physical/common-sense consistency ($P$)---}by analyzing them sequentially in the
CoT along $V\!\rightarrow\!A\!\rightarrow\!P$ before outputting three 1--5 score
lines. For evaluation, we follow the public protocol of~\cite{videoscore2} on
one in-domain benchmark~\cite{videoscore2} and four out-of-domain
benchmarks~\cite{li2025videoreward,kou2024t2vqa,tong2025mjvideo,bansal2025videophy2}.
For the compared models, we either use the released checkpoint or train models
independently with the same backbone and training set.
In this section, our investigations are conducted on the in-domain benchmark.
We will provide cross-benchmark evaluations in \cref{sec:experiments}.

\subsection{Probing Order Sensitivity and Serial Dependence}
\label{sec:diagnosis-probes}

\noindent{\textbf{Does the requested rubric order alter predicted scores?}}
Ideally, if each rubric is judged solely from the video and {its own specification},
scores should be invariant to the order $\pi$ in which the rubrics are
requested. 
We test this by holding the video, prompt, and {rubric definitions} fixed and varying only $\pi$: running the official checkpoint~\cite{videoscore2} greedily over all six possible permutations on all 500 VideoScore-Bench-v2 test videos. 
To quantify how much a predicted score moves under permutation, we introduce {$\mathrm{OrderRange}_{i,r}=\max_\pi s_{i,r}^{(\pi)}-\min_\pi s_{i,r}^{(\pi)}$, where $s_{i,r}^{(\pi)}$ is the score predicted for rubric $r$} when the rubrics are requested in order $\pi$.
As shown in Table~\ref{tab:order-drift}, 86.2\% of videos shift on at least {one rubric}.
More importantly, this drift grows along the predefined CoT chain
$V\!\rightarrow\!A\!\rightarrow\!P$, most sharply right after its head: the share of drifting videos rises from 40.2\% for $V$ to 62.2\% for $A$ and 65.8\% for $P$ (OrderRange 0.44, 0.69, and 0.74).
The results suggest that {fixed-order serial CoT training teaches VideoGRMs to lean on preceding CoT rather than judging each rubric solely from the video and prompt}.

\findingbox{1}{Serial rubric judges are sensitive to the requested {rubric}
order: merely permuting rubrics alters predicted scores on most samples.}

\begin{table}[t]
\centering
\caption{Order drift across all six rubric orders.}
\label{tab:order-drift}
\begin{tabular}{lcc}
\toprule
{Rubric} & OrderRange (Avg) & Drift (\%) \\
\midrule
Visual Quality & 0.44 & 40.2\% \\
Alignment & 0.69 & 62.2\% \\
Physics & 0.74 & 65.8\% \\
\midrule
All & -- & 86.2\% \\
\bottomrule
\end{tabular}
\end{table}

\begin{table}[t]
\centering
\caption{Free-continuation score intervention results. $\Delta$ is the change in the target's final expected score when the source score is 5 instead of 1 (95\% CI). Accuracy is for the target under the original rollout and with the source set to 1 or 5.}
\label{tab:free}
\resizebox{\columnwidth}{!}{
\begin{tabular}{llcccc}
\toprule
Intervention & Edge & $\Delta$ (5 vs.\ 1) & Original & $c{=}1$ & $c{=}5$ \\
\midrule
\multirow{3}{*}{Reasoning}
& $V\!\rightarrow\!A$ & $+0.34$ {\scriptsize[0.27, 0.41]} & {44.6} & 43.4 & 44.4 \\
& $V\!\rightarrow\!P$ & $+0.70$ {\scriptsize[0.61, 0.79]} & {42.4} & 39.8 & 41.6 \\
& $A\!\rightarrow\!P$ & $+0.12$ {\scriptsize[0.08, 0.17]} & 42.4 & {45.0} & 43.0 \\
\midrule
\multirow{3}{*}{Answer}
& $V\!\rightarrow\!A$ & $+1.32$ {\scriptsize[1.25, 1.39]} & {44.6} & 33.0 & 39.2 \\
& $V\!\rightarrow\!P$ & $+2.13$ {\scriptsize[2.04, 2.21]} & {42.4} & 20.2 & 27.6 \\
& $A\!\rightarrow\!P$ & $+0.32$ {\scriptsize[0.29, 0.34]} & {42.4} & 41.6 & 41.6 \\
\bottomrule
\end{tabular}}
\end{table}

\noindent{\textbf{Do earlier scores propagate to shift later judgments during decoding?}}
To test this bias directly, we first run greedy decoding on each sample and
locate the score tokens of {each rubric} in both the reasoning trace
(\emph{reasoning intervention}) and the final answer (\emph{answer
intervention}). At each identified position, we replace the {source rubric's}
score digit with $1$ or $5$, resume greedy decoding from the intervention
point, and measure the expected-score shift ($\Delta$) and accuracy on
{downstream target rubrics} across all 500 test videos.
As shown in Table~\ref{tab:free}, raising the source score
from 1 to 5 shifts target scores upward on every edge, most strongly on
$V\!\rightarrow\!P$ ($+0.70$ in reasoning, $+2.13$ in the final answer), where
setting the visual answer to 1 drops physics accuracy from 42.4 to 20.2 ($c{=}5$
likewise drops it to 27.6). Moreover, answer interventions have a much stronger
impact than reasoning interventions across all edges.
We hypothesize that the final-answer decoding relies heavily on immediately preceding answer scores, whereas unedited qualitative tokens in the source reasoning trace still anchor the judgment, dampening reasoning-level edits.

\findingbox{2}{During decoding, perturbing a single earlier score in either the
reasoning trace or the final answer propagates downstream, with final-answer
scores exerting markedly stronger anchoring.}

\begin{table}[t]
\centering
\caption{Answer-level free-continuation score interventions on \fixed and \rmix
in canonical $VAP$ order, aligned with the answer rows of Table~\ref{tab:free}.}
\label{tab:order-free}
\resizebox{\columnwidth}{!}{
\begin{tabular}{llcccc}
\toprule
Model & Edge & $\Delta$ (5 vs.\ 1) & Original & $c{=}1$ & $c{=}5$ \\
\midrule
\multirow{3}{*}{\fixed}
& $V\!\rightarrow\!A$ & $+0.91$ {\scriptsize[0.87, 0.96]} & 41.8 & 35.4 & {42.4} \\
& $V\!\rightarrow\!P$ & $+1.81$ {\scriptsize[1.73, 1.88]} & {40.0} & 19.8 & 29.8 \\
& $A\!\rightarrow\!P$ & $+0.38$ {\scriptsize[0.35, 0.41]} & 40.0 & 38.6 & {40.2} \\
\midrule
\multirow{3}{*}{\rmix}
& $V\!\rightarrow\!A$ & $+0.94$ {\scriptsize[0.89, 1.00]} & 44.2 & 32.0 & {46.8} \\
& $V\!\rightarrow\!P$ & $+1.50$ {\scriptsize[1.42, 1.58]} & {38.0} & 24.4 & 33.0 \\
& $A\!\rightarrow\!P$ & $+0.58$ {\scriptsize[0.53, 0.62]} & {38.0} & 32.6 & 37.8 \\
\bottomrule
\end{tabular}}
\end{table}

\begin{table*}[t]
\centering
\caption{\textbf{Comparison results on various VideoGRM training recipes.} OOD Avg. equally weights
VideoGen~\cite{li2025videoreward}, T2VQA~\cite{kou2024t2vqa}, MJ-Bench~\cite{tong2025mjvideo}, and VideoPhy2~\cite{bansal2025videophy2}. Best values are bold. For VideoScore2 we distinguish
\emph{(Report)}, copied from~\cite{videoscore2}, from \emph{(Reproduce)},
which re-trains the same recipe from Qwen2.5-VL-7B-Instruct~\cite{bai2025qwen25vl}.}
\label{tab:main}
\resizebox{\textwidth}{!}{
\begin{tabular}{llcccccccc}
\toprule
& & \multicolumn{3}{c}{In-domain benchmark}
& \multicolumn{5}{c}{Out-of-domain benchmarks} \\
\cmidrule(lr){3-5}\cmidrule(lr){6-10}
Stage & Method & Acc. $\uparrow$ & Relaxed $\uparrow$ & PLCC $\uparrow$
& Avg. $\uparrow$ & VideoGen $\uparrow$ & T2VQA $\uparrow$
& MJ-Bench $\uparrow$ & VideoPhy2 $\uparrow$ \\
\midrule
& VideoScore2 (Report)~\cite{videoscore2} & 39.81 & 87.04 & 53.23 & 50.01 & 50.79 & 52.36 & 66.88 & 30.02 \\
& VideoScore2 (Reproduce) & 40.53 & 86.27 & 51.54 & 49.11 & 51.41 & 48.79 & 64.61 & \textbf{31.63} \\
& \fixed & 42.60 & 87.07 & 55.53 & 50.91 & 54.11 & 53.35 & 64.93 & 31.23 \\
& \rmix & 39.60 & 87.73 & 53.57 & 51.25 & 55.35 & 52.47 & 65.71 & 31.45 \\
\rowcolor{lightgreen}
\cellcolor{white}\multirow{-5}{*}{SFT} & \videoprrsft & \textbf{43.47} & \textbf{89.60} & \textbf{58.34} & \textbf{53.46} & \textbf{56.45} & \best{57.52} & \textbf{68.53} & 31.35 \\
\midrule
& VideoScore2 (Report)~\cite{videoscore2} & 44.35 & 90.78 & 60.37 & 50.37 & 51.53 & 50.60 & 65.77 & 33.58 \\
& VideoScore2 (Reproduce) & 43.27 & 91.73 & 61.71 & 50.35 & 53.34 & 46.49 & 66.87 & 34.70 \\
& \fixed & 44.87 & 91.80 & 65.19 & 53.09 & 56.69 & \textbf{54.77} & 65.94 & \best{34.95} \\
& \rmix & 46.73 & 92.67 & \best{67.23} & 52.40 & 57.01 & 54.12 & 64.88 & 33.58 \\
\rowcolor{lightgreen}
\cellcolor{white}\multirow{-5}{*}{GRPO-based RL} & \videoprrgrpo & \best{49.93} & \best{92.93} & 66.81
& \best{54.49} & \best{59.64} & 54.23 & \best{69.40} & 34.67 \\
\bottomrule
\end{tabular}}
\end{table*}

\noindent{\textbf{Can training across all rubric orders restore final scoring robustness?}}
A natural hypothesis is that order sensitivity and downstream score propagation
stem from training exclusively in one fixed rubric order. To test whether
shuffling rubric orders during training eliminates serial dependence under a
clean setup, we train two matched SFT models from
Qwen2.5-VL~\cite{bai2025qwen25vl} on VideoFeedback2~\cite{videoscore2} using block-structured,
score-stripped CoTs (removing explicit in-rationale score digits so rubric
blocks can be cleanly permuted without trivial score leakage): \fixed uses
canonical $VAP$ as the fixed-order control, while \rmix balances all six
permutations synchronously across prompt, CoT, and answer. Across all 500 test
videos, we evaluate both models with the same answer-level score interventions
in canonical $VAP$ order to measure downstream propagation ($\Delta$ and target
accuracy; Table~\ref{tab:order-free}), and run greedy decoding across all six
permutations to measure cross-order drift (Macro $\mathrm{OrderRange}$) and
per-position accuracy. Even on the clean \fixed baseline, answer-level
propagation remains substantial ($+0.91/+1.81/+0.38$, mean $+1.03$; $c{=}1$ on
$V$ drops physics accuracy from 40.0 to 19.8). Crucially, training across all
rubric orders (\rmix) fails to resolve this issue: downstream propagation stays
undiminished ($+0.94/+1.50/+0.58$, mean $+1.00$; $38.0\rightarrow 24.4$), Macro
$\mathrm{OrderRange}$ even worsens from 0.607 to 1.039 (any drift
$83.8\%\rightarrow 97.6\%$), and preceding history still lowers later-position
accuracy (physics reaches 45.2 at position 1 vs.\ 37.9/40.3 at positions 2/3;
\cref{sec:app-diagnosis}).

\findingbox{3}{Training across all rubric orders fails to eliminate serial
dependence or restore score robustness: downstream answer propagation remains
undiminished while cross-order score drift even worsens.}

\noindent{\textbf{Discussion.}}
Order permutations and serial conditioning both undermine score robustness, and
even all-order training fails to fix the structural root cause in
Eq.~\ref{eq:serial}. These probing results motivate us to rethink the training
recipe of VideoGRMs and propose Video Reward with Parallel Rubric Reasoning (\videoprr):
\textbf{\emph{reasoning across rubrics is performed independently in a parallel
manner, but still in a unified model.}} We show our detailed technical designs
in the following section.

\section{\videoprr}
\label{sec:method}

\subsection{Factorized Generation with Shared Evidence}

To preserve {shared representation learning across rubrics} while removing cross-rubric
token visibility, \videoprr shares one multimodal model and video representation
across {$\mathcal{R}$} while giving each {rubric} an isolated
autoregressive branch:
\begin{equation}
{p(\{y_r\}_{r\in\mathcal{R}}\mid x)
=\prod_{r\in\mathcal{R}}p(y_r\mid x,r)}.
\label{eq:prr}
\end{equation}
Unlike serial rubric reasoning (Eq.~\ref{eq:serial}), one branch's sampled errors cannot enter another branch's context.

\subsection{Training}
\label{sec:training}

Generative video reward models typically follow a two-stage SFT-then-RL
pipeline~\cite{videoscore2,unifiedrewardthink,vrthinker}. Under
Eq.~\ref{eq:prr}, we adapt both stages so that all {rubrics in $\mathcal{R}$}
share model parameters and supervision while keeping their reasoning histories
isolated.

\noindent{\textbf{SFT stage.}}
Given {multi-rubric annotations $\{y_r^\star\}_{r\in\mathcal{R}}$} for an input
$x$, serial SFT concatenates all $K$ rubrics into one target response along a
chosen order $\pi$. Instead, we decompose each annotated video into $K$
{single-rubric instances $\{(x, r, y_r^\star)\}_{r\in\mathcal{R}}$} and
train one shared model with standard next-token cross-entropy to generate only
{$y_r^\star$ from $(x, r)$}, preserving all rationale and score
supervision without cross-rubric conditioning.

\begin{table*}[t]
\centering
\caption{\textbf{Comparison results on the in-domain VideoScore-Bench-v2 benchmark~\cite{videoscore2}.} We calculate the results of GPT-6-Astra[High]~\cite{openai2026gpt6astra} by calling the API. Except for this, all other results are sourced from the previous works.
``--'' marks unreported {results. \textbf{Bold}} and \underline{underline} indicate the best and second-best results.}
\label{tab:published}
\resizebox{\textwidth}{!}{
\begin{tabular}{llcccccccccccc}
\toprule
& & \multicolumn{4}{c}{Accuracy} & \multicolumn{4}{c}{Relaxed Accuracy}
& \multicolumn{4}{c}{PLCC} \\
\cmidrule(lr){3-6}\cmidrule(lr){7-10}\cmidrule(lr){11-14}
Method & Venue & Visual & Align & Phy & Avg & Visual & Align & Phy & Avg
& Visual & Align & Phy & Avg \\
\midrule
\multicolumn{14}{c}{\textbf{General MLLMs}} \\
\midrule
{Claude-Sonnet-4~\cite{anthropic2025claude4}} & {Anthropic25} & {33.07} & {29.86} & {23.85} & {28.93} & {76.35} & {76.95} & {61.92} & {71.74} & {20.17} & {30.64} & {18.01} & {22.94} \\
{Gemini-2.5-Pro~\cite{comanici2025gemini25}} & {Google25} & {29.92} & {29.72} & {24.07} & {27.90} & {71.49} & {70.88} & {61.45} & {67.94} & {26.71} & {32.96} & {19.75} & {26.47} \\
{GPT-5~\cite{openai2025gpt5}} & {OpenAI25} & {30.72} & {27.91} & {20.08} & {26.24} & {73.90} & {72.29} & {60.84} & {69.01} & {13.38} & {23.34} & {17.24} & {17.99} \\
GLM-4.1V-9B~\cite{glm41v} & arXiv25 & 33.27 & 31.46 & 21.42 & 28.72 & 80.76 & 77.15 & 61.22 & 73.04 & 28.03 & 16.80 & 10.18 & 18.34 \\
{GPT-6-Astra[High]~\cite{openai2026gpt6astra}} & {OpenAI26} & {43.23} & {44.04} & {35.76} & {41.01} & {87.27} & {90.10} & {80.00} & {85.79} & {55.81} & {59.42} & {44.28} & {53.17} \\
\midrule
\multicolumn{14}{c}{\textbf{Reward/Scoring Models for Image}} \\
\midrule
ImageReward~\cite{xu2023imagereward} & NeurIPS23 & 29.06 & 28.06 & 27.26 & 28.13 & 65.13 & 68.94 & 61.72 & 65.26 & 28.23 & 40.76 & 23.26 & 30.75 \\
DeQA-Score~\cite{you2025deqa} & CVPR25 & 36.87 & 28.66 & 32.06 & 32.53 & 85.37 & 77.15 & 80.96 & 81.16 & 44.87 & 23.96 & 29.73 & 32.85 \\
Q-Insight~\cite{li2025qinsight} & NeurIPS25 & 33.60 & 30.60 & 31.00 & 31.73 & 81.40 & 77.40 & 75.60 & 78.13 & 41.05 & 25.44 & 27.54 & 31.34 \\
\midrule
\multicolumn{14}{c}{\textbf{Reward/Scoring Models for Video}} \\
\midrule
VideoScore-v1.1~\cite{he2024videoscore} & EMNLP24 & 41.48 & 34.87 & 38.88 & 38.41 & 90.98 & 82.37 & 86.97 & 86.77 & 49.00 & 30.90 & 47.00 & 42.30 \\
VideoReward~\cite{li2025videoreward} & NeurIPS25 & 23.45 & 28.86 & -- & 26.16 & 60.32 & 67.74 & -- & 64.03 & 46.36 & 48.31 & -- & 47.34 \\
UnifiedReward~\cite{unifiedreward} & arXiv25 & 25.20 & 27.20 & 22.80 & 25.07 & 71.00 & 64.80 & 68.00 & 67.93 & 58.61 & 43.91 & 53.64 & 52.05 \\
VisionReward~\cite{xu2024visionreward} & AAAI26 & 41.28 & 33.47 & 35.07 & 36.61 & 87.17 & 84.37 & 82.16 & 84.57 & 46.85 & 45.32 & 38.25 & 43.47 \\
Q-Align~\cite{wu2024qalign} & ICML24 & 28.66 & 28.06 & 27.86 & 28.19 & 75.55 & 69.74 & 68.94 & 71.41 & 54.71 & 34.01 & 37.78 & 42.17 \\
AIGVE-MACS~\cite{liu2025aigvemacs} & CVPRW26 & 20.12 & 12.48 & 14.09 & 15.56 & 62.37 & 46.48 & 45.27 & 51.37 & 27.30 & 6.90 & 13.03 & 15.74 \\
VideoPhy2-AutoEval~\cite{bansal2025videophy2} & ICLR26 & -- & 28.46 & 16.23 & 22.35 & -- & 73.75 & 52.31 & 63.03 & -- & 35.42 & 25.41 & 30.42 \\
DOVER~\cite{wu2023dover} & ICCV23 & 39.08 & 31.06 & 31.86 & 34.00 & 84.77 & 74.75 & 75.92 & 78.48 & 50.24 & 32.83 & 33.00 & 38.69 \\
VideoScore2~\cite{videoscore2} & arXiv25 & 50.10 & 43.88 & \second{39.08} & 44.35 & 92.99 & 91.38 & 87.98 & 90.78 & 65.78 & 62.60 & 52.73 & 60.37 \\
{Q-Save~\cite{qsave}} & {arXiv25} & {--} & {--} & {--} & {--} & {--} & {--} & {--} & {--} & {49.25} & {58.70} & {38.57} & {48.84} \\
SG-PVR~\cite{kim2026sgpvr} & arXiv26 & 43.60 & 39.80 & 38.20 & 40.53 & 93.80 & 82.60 & 83.20 & 86.53 & 58.50 & 56.60 & 51.70 & 55.60 \\
\midrule
\rowcolor{lightgreen}
Ours(7B) & -- & \second{52.40} & \second{48.40} & \best{49.00} & \second{49.93} & \second{94.20} & \second{93.00} & \second{91.60} & \second{92.93} & \second{68.83} & \second{67.25} & \second{64.36} & \second{66.81} \\
\rowcolor{lightblue}
$\Delta$ over best baseline & & +2.30 & +4.52 & +9.92 & +5.58 & +0.40 & +1.62 & +3.62 & +2.15 & +3.05 & +4.65 & +10.72 & +6.44 \\
\rowcolor{lightgreen}
Ours(9B) & -- & \best{54.40} & \best{53.20} & \best{49.00} & \best{52.20} & \best{97.40} & \best{94.00} & \best{93.60} & \best{95.00} & \best{74.06} & \best{72.15} & \best{66.83} & \best{71.02} \\
\rowcolor{lightblue}
$\Delta$ over best baseline & & +4.30 & +9.32 & +9.92 & +7.85 & +3.60 & +2.62 & +5.62 & +4.22 & +8.28 & +9.55 & +13.19 & +10.65 \\
\bottomrule
\end{tabular}}
\end{table*}

\noindent{\textbf{GRPO-based RL stage.}}
In group-based RL~\cite{shao2024deepseekmath}, serial judges roll out full
{$K$-rubric} chains and update each chain as a single sequence. Under
\videoprr, each {rubric branch $r\in\mathcal{R}$} independently samples $G$ rollouts
{$\{y_{r,g}\}_{g=1}^{G}$ from $p_\theta(\cdot\mid x,r)$}, and we couple the
{rubrics} only through the reward so that holistic {multi-rubric}
supervision is retained without restoring cross-rubric token visibility.
Concretely, pairing the $g$-th rollout across the $K$ branches forms a joint
candidate {$z_g=\{y_{r,g}\}_{r\in\mathcal{R}}$}, which receives a shared task
reward {$R_g=R(z_g,s^\star)$} against ground-truth scores
{$s^\star=\{s_r^\star\}_{r\in\mathcal{R}}$}. Combining {$R_g$} with a branch-local
format reward {$f_{r,g}$} and normalizing within branch {$r$} gives
\begin{equation}
{\tilde R_{r,g}=R_g+\lambda_f f_{r,g},\qquad
A_{r,g}=\frac{\tilde R_{r,g}-\mu_r}{\sigma_r+\epsilon}},
\label{eq:branch-advantage}
\end{equation}
where {$\mu_r$ and $\sigma_r$ are computed over the $G$ rollouts of branch $r$, and} $\lambda_f$ is a hyper-parameter.
We then optimize the shared policy via a token-averaged GRPO objective with KL
regularization.
For detailed reward design and full GRPO objective, please refer to \cref{sec:app-training}.

\subsection{Inference Optimization}
\label{sec:serving-method}

Naive inference of \videoprr requires running $K$ separate requests per video,
which repeats video encoding and multimodal prefill for every rubric. Because
visual tokens and the shared prompt dominate the input (\eg, 85.5\% of tokens in
our setup), this redundancy inflates prefill compute and KV-cache memory
linearly with $K$, severely hurting serving throughput. Therefore, we adopt a
\textbf{Shared-Prefix Fan-Out Serving} strategy. Since all $K$ branches share the same
video--prompt prefix $x$ and differ only in their rubric suffixes, we encode
each video and prefill $x$ once into read-only paged KV
blocks~\cite{kwon2023vllm}, and then fan out the $K$ branches in parallel so
that each reads the shared blocks in place while keeping only a private KV cache
to decode {$y_r$} (schematic in \cref{fig:serving-schematic} and details in \cref{sec:app-serving-method}).

\section{Experiments}
\label{sec:experiments}

\subsection{Setup}

\begin{figure}[t]
\centering
\includegraphics[width=\columnwidth]{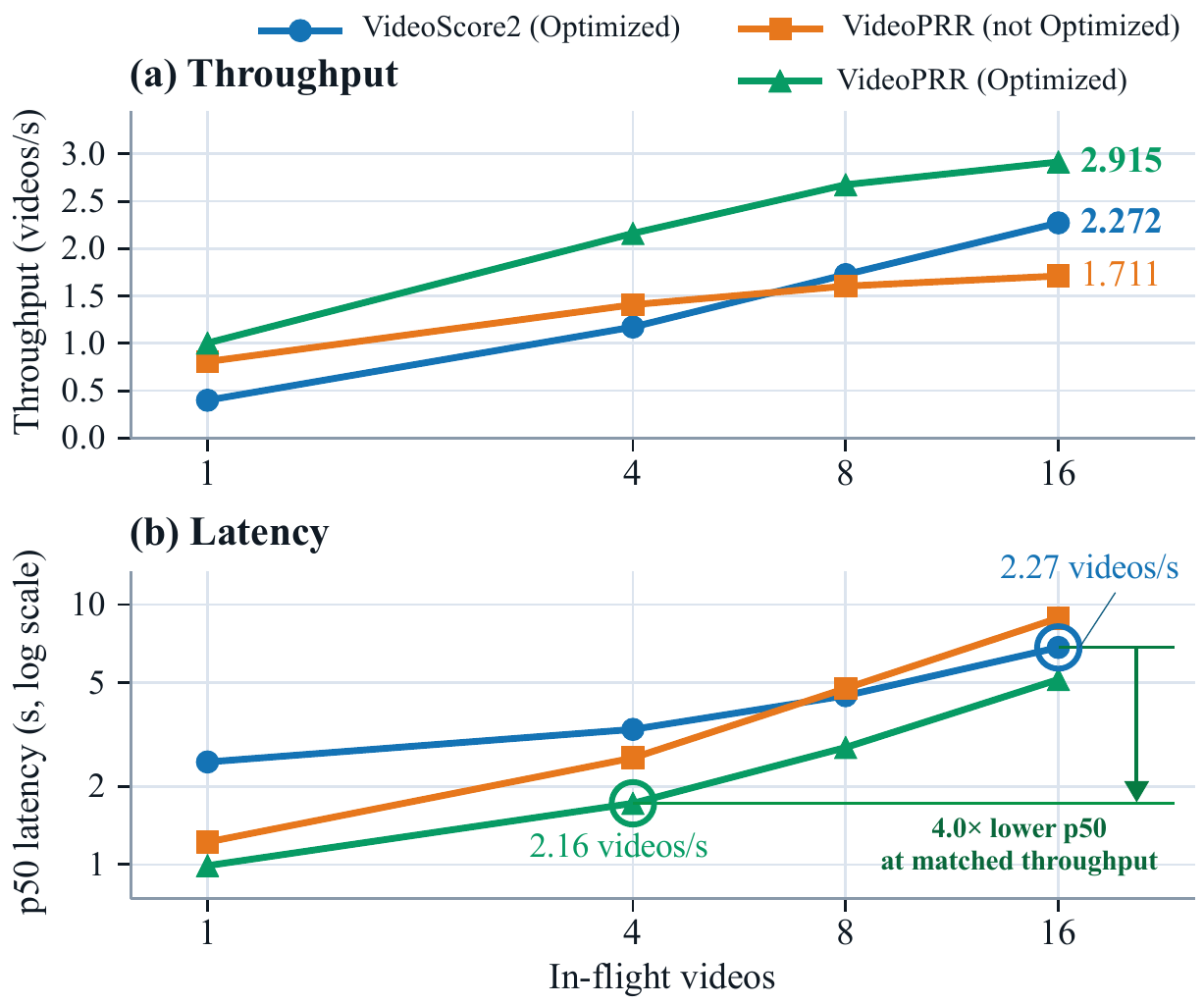}
\caption{\textbf{Overhead analysis during inference.}
We apply Shared-Prefix Fan-Out Serving on our \videoprr and compare it against the not-optimized variant and the optimized VideoScore2 baseline {across 1--16} in-flight videos. 
With {this optimization, \videoprr avoids repeated} video encoding and prompt prefill, achieving higher {throughput and lower} latency than the serial reasoning baseline.}
\label{fig:serving}
\end{figure}

\noindent{\textbf{Implementation details.}}
For fair comparison with existing open-weight methods, we follow the basic
training setting of VideoScore2~\cite{videoscore2}, i.e., assessing {three rubrics---\emph{Visual Quality}, \emph{Text-to-Video Alignment}, and \emph{Physical Consistency}---}for the given generated video. 
We unpack the 26,634 multi-rubric SFT annotations from VideoFeedback2 dataset \cite{videoscore2} into 79,902 single-rubric instances to support {rubric-isolated} SFT training. 
During RL training, \videoprrgrpo samples $G=8$ rollouts per branch under similar graded joint reward as in \cite{videoscore2} with $\lambda_f=0.1$. For detailed reward design, full GRPO objective, and hyperparameters, please refer to \cref{sec:app-training,sec:app-hyperparams}. 
We train our \videoprr on the pretrained Qwen2.5-VL-7B-Instruct~\cite{bai2025qwen25vl} and Qwen3.5-9B~\cite{qwen35}, which are noted as Ours(7B) and Ours(9B), respectively.

\noindent{\textbf{Benchmarks \& evaluation metrics.}}
We compare our methods against existing video reward models on one in-domain benchmark \cite{videoscore2}, and four out-of-domain benchmarks (\cite{li2025videoreward,kou2024t2vqa,tong2025mjvideo,bansal2025videophy2}). 
Specifically, VideoScore-Bench-v2~\cite{videoscore2} evaluates fine-grained pointwise scoring across {the three rubrics (visual quality, text--video alignment, and physical consistency)} via metrics of macro-averaged exact Accuracy, Relaxed Accuracy, and PLCC.
VideoGen-RewardBench~\cite{li2025videoreward} and T2VQA-DB~\cite{kou2024t2vqa} measure pairwise human-preference ranking via preference accuracy with {ties. MJ-Bench-Video}~\cite{tong2025mjvideo} and VideoPhy2-test~\cite{bansal2025videophy2} evaluate pointwise {multi-rubric} video quality and physical/semantic plausibility with overall accuracy and the mean of semantic/physical accuracy, respectively. On these four OOD benchmarks, we follow the evaluation protocol of~\cite{videoscore2} and also report the average scores.
Please refer to \cref{sec:app-benchmarks} for more details about the benchmarks and metrics.

\subsection{Ablation Studies}
\label{sec:ablation}
\label{sec:serving-exp}

\begin{figure*}[t]
    \centering
    \includegraphics[width=0.95\textwidth]{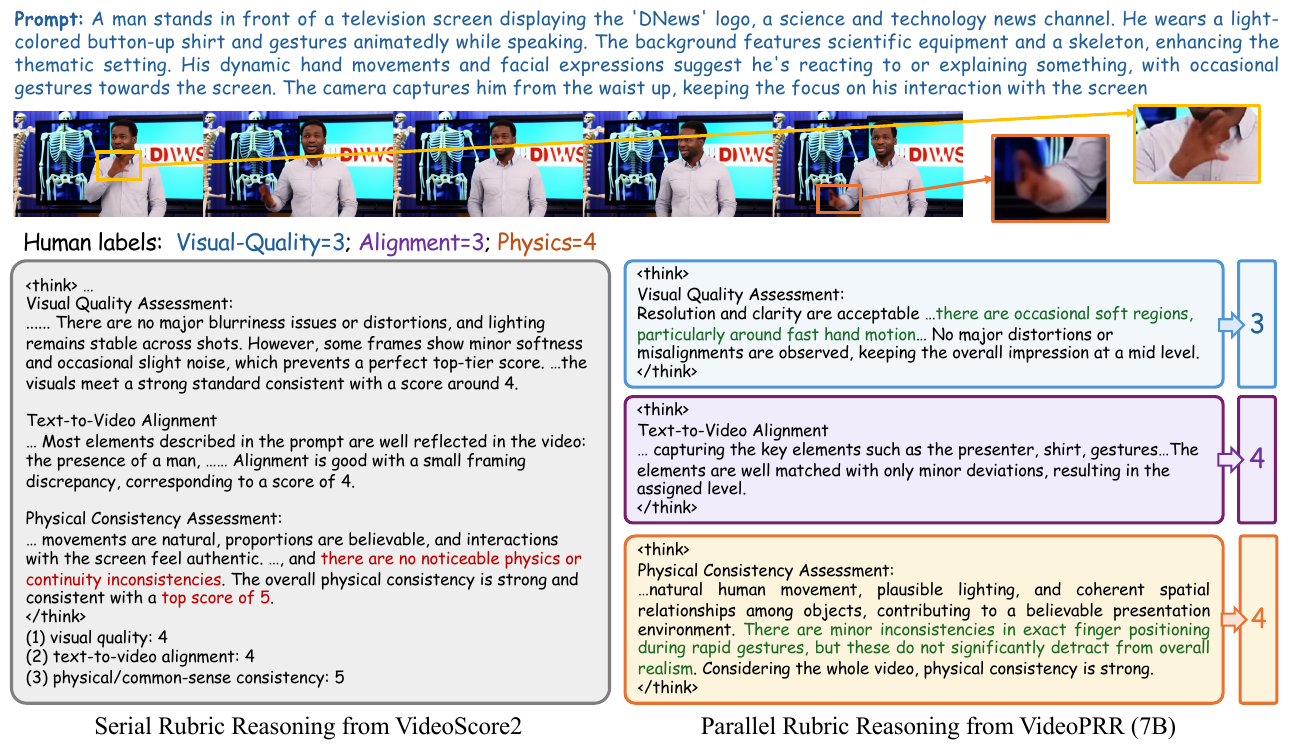}
    \vspace{-4pt}
    \caption{\textbf{Visualization of {pointwise} rubric reasoning on VideoScore-Bench-v2.} VideoScore2~\cite{videoscore2} performs serial reasoning, overrating all the rubrics and ignoring detailed visual artifacts and physical inconsistency. Instead, \videoprr performs parallel rubric reasoning, {capturing} motion blur and finger artifacts {and achieving} higher consistency with human {judgments}.}
    \label{fig:case-comparison}
    \vspace{-6pt}
\end{figure*}

\noindent{\textbf{{Comparison of training recipes.}}}
We first compare serial and parallel recipes across both SFT and RL stages under matched data and rewards, and results are shown in Table~\ref{tab:main}.
Compared with a direct existing baseline, VideoScore2 \cite{videoscore2}, \videoprr showcases clear strengths across the two stages.
Structured score-stripped CoT (\fixed) and all-order training (\rmix; Sec.~\ref{sec:diagnosis-probes}) bring moderate improvements over the reproduced serial baseline, especially after RL. Nevertheless, \videoprr outperforms both variants across SFT and RL, especially on the OOD benchmarks, confirming that shuffling rubric orders within a serial chain cannot match parallel rubric reasoning.

\begin{table}[t]
\vspace{-4pt}
\centering
\caption{\textbf{Comparison results on the out-of-domain benchmarks~\cite{li2025videoreward,kou2024t2vqa,tong2025mjvideo,bansal2025videophy2}.} 
$^\dagger$: VR-Thinker~\cite{vrthinker} is trained on VideoGen-RewardBench~\cite{li2025videoreward} training data. $^\ddagger$ {denotes} the method is re-evaluated from released checkpoint with test-set-optimal thresholds. Instead, on our method, we use fixed rules following \cite{videoscore2}. We gray out the results of the methods that are not open-source for fair comparison.}
\label{tab:published-ood}
\vspace{-4pt}
\resizebox{\columnwidth}{!}{
\begin{tabular}{llccccc}
\toprule
& & & \multicolumn{2}{c}{OOD Preference} & \multicolumn{2}{c}{OOD Point Score} \\
\cmidrule(lr){4-5}\cmidrule(lr){6-7}
Method & Venue & Avg. & VideoGen & T2VQA & MJ-Bench & VideoPhy2 \\
\midrule
\multicolumn{7}{c}{\textbf{Reward/Scoring Models for Image}} \\
\midrule
ImageReward~\cite{xu2023imagereward} & NeurIPS23 & 37.40 & 47.14 & 43.46 & 37.51 & 21.48 \\
DeQA-Score~\cite{you2025deqa} & CVPR25 & 40.54 & 53.88 & 35.22 & 44.19 & 28.85 \\
Q-Insight~\cite{li2025qinsight} & NeurIPS25 & 46.05 & 54.05 & 46.65 & 52.58 & 30.90 \\
\midrule
\multicolumn{7}{c}{\textbf{Reward/Scoring Models for Video}} \\
\midrule
VideoScore-v1.1~\cite{he2024videoscore} & EMNLP24 & 38.87 & 16.79 & 39.18 & \second{71.57} & 27.95 \\
VideoReward~\cite{li2025videoreward} & NeurIPS25 & 44.73 & \second{59.69} & 36.15 & 51.75 & 31.33 \\
UnifiedReward~\cite{unifiedreward} & arXiv25 & 37.22 & 53.31 & 50.39 & 23.18 & 22.02 \\
VisionReward~\cite{xu2024visionreward} & AAAI26 & 42.86 & 54.31 & 37.64 & 56.91 & 22.58 \\
Q-Align~\cite{wu2024qalign} & ICML24 & 32.62 & 42.05 & 43.24 & 21.97 & 23.22 \\
AIGVE-MACS~\cite{liu2025aigvemacs} & CVPRW26 & 30.48 & 37.09 & 36.91 & 31.00 & 16.93 \\
VideoPhy2-AutoEval~\cite{bansal2025videophy2} & ICLR26 & 29.13 & 30.75 & 24.12 & 24.00 & \best{37.64} \\
DOVER~\cite{wu2023dover} & ICCV23 & 42.70 & 54.27 & 44.62 & 43.69 & 28.21 \\
VideoScore2~\cite{videoscore2} & arXiv25 & 50.37 & 51.53 & 50.60 & 65.77 & 33.58 \\
\closed{VR-Thinker$^\dagger$~\cite{vrthinker}} & \closed{ICML26} & \closed{--} & \closed{71.80} & \closed{--} & \closed{--} & \closed{--} \\
\closed{Q-Save~\cite{qsave}} & \closed{arXiv25} & \closed{--} & \closed{56.63} & \closed{59.45} & \closed{--} & \closed{--} \\
\closed{PRFL~\cite{mi2026prfl}} & \closed{CVPRF26} & \closed{--} & \closed{57.59} & \closed{--} & \closed{--} & \closed{--} \\
GT-SVJ$^\ddagger$~\cite{shekhar2026gtsvj} & CVPR26 & 52.56 & 56.53 & \second{63.45} & 61.24 & 29.00 \\
\closed{SPIRAL~\cite{yang2026spiral}} & \closed{arXiv26} & \closed{--} & \closed{57.31} & \closed{--} & \closed{--} & \closed{--} \\
SG-PVR$^\ddagger$~\cite{kim2026sgpvr} & arXiv26 & 49.37 & 48.04 & 47.86 & 64.84 & 36.76 \\
\closed{PRISM~\cite{wu2026prism}} & \closed{arXiv26} & \closed{--} & \closed{61.68} & \closed{--} & \closed{--} & \closed{--} \\
\closed{Reward Lightning~\cite{cheng2026rewardlightning}} & \closed{ECCV26} & \closed{--} & \closed{72.24} & \closed{--} & \closed{--} & \closed{--} \\
PhyProbe$^\ddagger$~\cite{ku2026phyprobe} & NeurIPS26 & 51.76 & 54.18 & 61.03 & 61.98 & 29.83 \\
\midrule
\rowcolor{lightgreen}
Ours(7B) & -- & \second{54.49} & 59.64 & 54.23 & 69.40 & 34.67 \\
\rowcolor{lightgreen}
Ours(9B) & -- & \best{58.56} & \best{61.51} & \best{63.56} & \best{71.98} & \second{37.18} \\
\bottomrule
\end{tabular}}
\end{table}

\noindent{\textbf{Serving efficiency.}}
To validate the effectiveness of the Shared-Prefix Fan-Out Serving strategy proposed in Sec.~\ref{sec:serving-method}, we benchmark closed-loop throughput and latency with a fixed vLLM~\cite{kwon2023vllm} backend on single NVIDIA H20 GPU.
As shown in Fig.~\ref{fig:serving}, without optimization, running the $K$ branches as separate requests repeats video encoding and prompt prefill, limiting throughput to 1.711\,videos/s with 8.87\,s p50 latency at 16 in-flight videos. With Shared-Prefix Fan-Out, \videoprr processes the shared prefix only once, raising throughput to 2.915\,videos/s ($+70.4\%$) and lowering p50 latency to 5.15\,s. Compared with optimized VideoScore2, unoptimized \videoprr is slower at more than 8 in-flight videos, whereas optimized \videoprr achieves higher throughput across all concurrency levels and cuts p50 latency by $4.0\times$ at matched ${\sim}2.2$\,videos/s throughput (1.72\,s vs.\ 6.84\,s). Please refer to \cref{sec:app-lim} for more discussions.

\begin{figure}[t]
    \vspace{-8pt}
    \centering
    \includegraphics[width=\columnwidth]{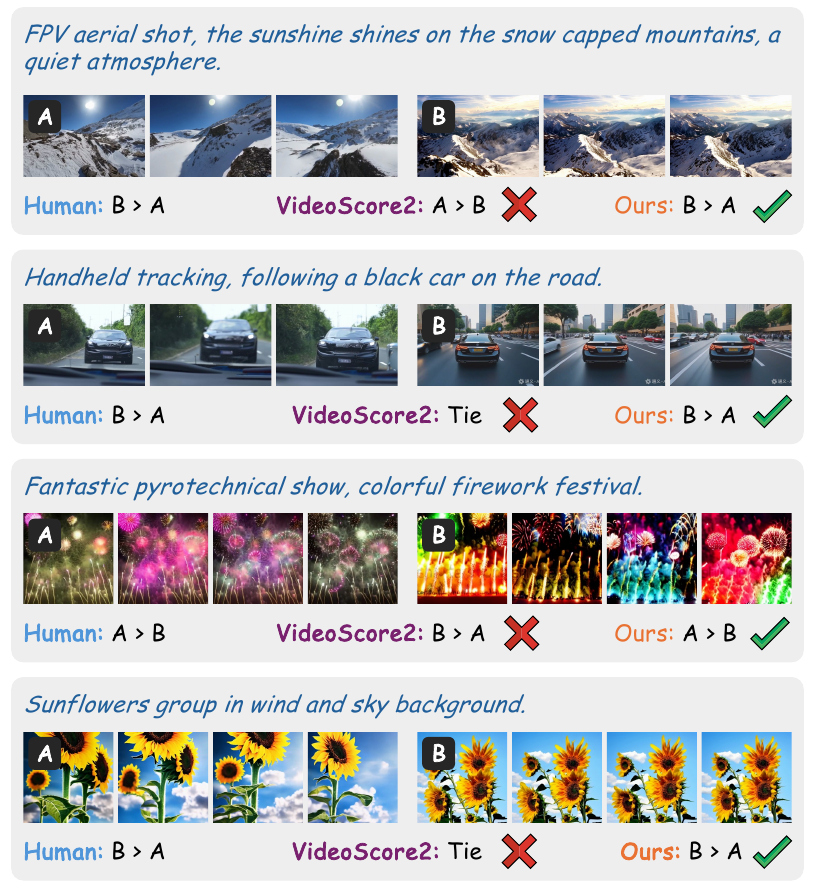}
    \vspace{-4pt}
    \caption{\textbf{OOD pairwise preference cases} on VideoGen-RewardBench~\cite{li2025videoreward} (top two) and T2VQA-DB~\cite{kou2024t2vqa} (bottom two). VideoScore2~\cite{videoscore2} errs or ties, while \videoprr matches humans.}
    \label{fig:case-comparison-2}
\end{figure}

\subsection{Comparison with Existing Methods}

In Tables~\ref{tab:published} and~\ref{tab:published-ood}, we compare our method with existing reward models. 
\videoprr surpasses all open-weight video reward models on VideoScore-Bench-v2 across
every {rubric} and metric, and likewise leads all full-suite open-weight models on OOD Average score. 
We also expand our method to the Qwen3.5-9B base model, and we observe clearly better results on all benchmarks and all metrics.

\subsection{Qualitative Analysis}
\label{sec:qualitative}
We provide qualitative visualizations on pointwise reasoning and pairwise ranking tasks to illustrate the effectiveness of our method. As shown in Fig.~\ref{fig:case-comparison}, \videoprr correctly captures the motion blur and finger artifacts in the video, whereas VideoScore2 overlooks them.
In addition, ranking results in Fig.~\ref{fig:case-comparison-2} show that \videoprr consistently matches human judgments across diverse scenes, whereas VideoScore2 flips rankings or predicts ties.

\section{Conclusion}
In this work, we reveal that evaluating distinct rubrics within a single serial CoT induces an inherent cross-rubric bias in generative video reward models.
Through order-permutation, score-intervention, and controlled training-order probes, we show that conditioning on earlier rubric outputs causes order sensitivity and downstream score propagation that even all-order training fails to remove.
Motivated by these findings, we propose \videoprr, a parallel rubric reasoning framework for video reward models that pairs shared perception with isolated rubric-level reasoning.
Combined with carefully designed training recipes and serving strategy, \videoprr achieves the state-of-the-art performance on both in-domain and out-of-domain benchmarks, without sacrificing serving efficiency.
We expect this work can bring new perspectives on the design of efficient and effective video reward models.

{\small
\bibliographystyle{ieeenat_fullname}
\bibliography{references}
}

\clearpage
\twocolumn[{%
   \centering
   \Large
   \textbf{\thetitle}\\
   \vspace{0.5em}Appendix \\
   \vspace{1.0em}
}]
\appendix
\setcounter{equation}{0}
\setcounter{table}{0}
\setcounter{figure}{0}
\renewcommand{\theequation}{A\arabic{equation}}
\renewcommand{\thetable}{A\arabic{table}}
\renewcommand{\thefigure}{A\arabic{figure}}

This Appendix provides further technical details of \videoprr (\cref{sec:app-method}), extended experimental setups, diagnostic and ablation results, and additional qualitative cases (\cref{sec:app-exp}), followed by further discussions on serving scaling and future directions (\cref{sec:app-lim}).

\section{More Details about \videoprr}
\label{sec:app-method}

\subsection{Training Formulation, Reward Design, and GRPO Objective}
\label{sec:app-training}

\begin{figure*}[t]
    \centering
    \includegraphics[width=\textwidth]{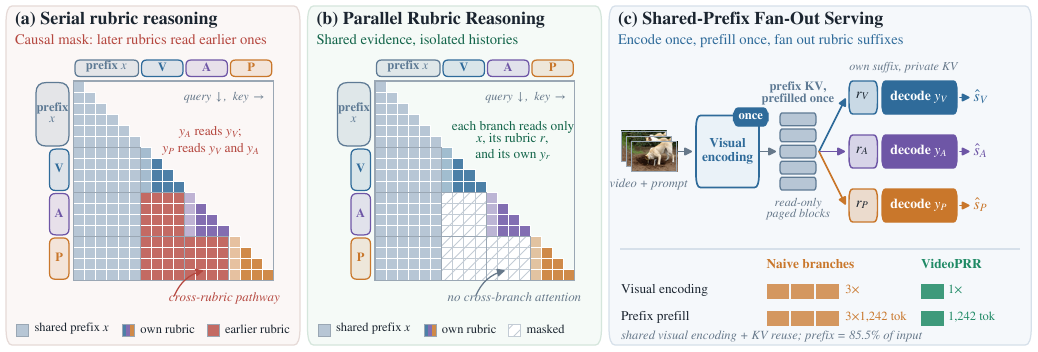}
    \caption{\textbf{Schematic of branch-isolated attention and Shared-Prefix Fan-Out Serving.}
    (a)~Serial rubric reasoning applies a single causal mask over the concatenated chain, so later rubrics attend to earlier generated rationales and scores.
    (b)~\videoprr lets each branch attend only to the shared video--prompt prefix $x$, its own rubric specification $r$, and its own trajectory $y_r$, masking out tokens from other branches.
    (c)~At inference time, \videoprr encodes each video and prefills the shared prefix $x$ once ($1{,}242$ tokens on average, or $85.5\%$ of each branch input on VideoScore-Bench-v2) into read-only paged KV blocks, and fans out the $K$ rubric suffixes in parallel with lightweight private KV caches.}
    \label{fig:serving-schematic}
\end{figure*}

\noindent{\textbf{Rubric-isolated SFT formulation.}}
Given a video--prompt input $x$ and multi-rubric annotations $\{y_r^\star\}_{r\in\mathcal{R}}$ across $K=|\mathcal{R}|$ evaluation rubrics $\mathcal{R}$, serial SFT concatenates all rationales and scores into one target sequence along a chosen rubric order $\pi$ (Eq.~(\ref{eq:serial})).
Under the factorized formulation of \videoprr (Eq.~(\ref{eq:prr})), we instead split each annotated video into $K$ single-rubric training instances $\{(x, r, y_r^\star)\}_{r\in\mathcal{R}}$.
On VideoFeedback2~\cite{videoscore2} with $\mathcal{R}=\{V,A,P\}$ ($K=3$), unpacking the $26{,}634$ multi-rubric training records gives $79{,}902$ single-rubric instances while keeping all human scores and rationale supervision unchanged.
We train a single shared multimodal policy $p_\theta$ with standard next-token cross-entropy to predict $y_r^\star$ from $(x, r)$ alone. All rubrics thus continue to share visual representations and model parameters, but no longer see tokens generated for other rubrics (Fig.~\ref{fig:serving-schematic}(a,b)).

\smallskip
\noindent{\textbf{Detailed reward design.}}
In the GRPO-based RL stage (\cref{sec:training}), each rubric branch $r\in\mathcal{R}$ independently samples $G=8$ rollouts $\{y_{r,g}\}_{g=1}^{G}$ from $p_\theta(\cdot\mid x,r)$ for an input $x$.
To keep holistic multi-rubric supervision without reintroducing cross-branch attention, we pair the $g$-th rollout from each of the $K=3$ branches into a joint candidate $z_g=\{y_{r,g}\}_{r\in\mathcal{R}}$.
From each branch output $y_{r,g}$, we parse the predicted integer score $\hat s_{r,g}\in\{1,\dots,5\}$ and measure its absolute error $e_{r,g}=|\hat s_{r,g}-s_r^\star|$ against the human label $s_r^\star$ (with $s^\star=\{s_r^\star\}_{r\in\mathcal{R}}$).
Following VideoScore2~\cite{videoscore2}, the shared task reward $R_g=R(z_g,s^\star)$ is defined as a graded multi-rubric accuracy score (with $R_g=0$ if any $\hat s_{r,g}$ fails to parse):
\begin{equation}
R_g =
\begin{cases}
1.0, & \sum_{r\in\mathcal{R}} e_{r,g} = 0, \\
0.7, & \max_{r\in\mathcal{R}} e_{r,g} \le 1,\ \sum_{r\in\mathcal{R}} e_{r,g} = 1, \\
0.4, & \max_{r\in\mathcal{R}} e_{r,g} \le 1,\ \sum_{r\in\mathcal{R}} e_{r,g} = 2, \\
0.1, & \max_{r\in\mathcal{R}} e_{r,g} \le 1,\ \sum_{r\in\mathcal{R}} e_{r,g} = 3, \\
0,   & \text{otherwise}.
\end{cases}
\label{eq:supp-joint-reward}
\end{equation}
Each rollout $y_{r,g}$ also receives a binary branch-local format reward $f_{r,g}\in\{0,1\}$, set to $1$ when $y_{r,g}$ contains a closed \texttt{<think>...</think>} block followed by a valid 1--5 integer score for rubric $r$, and $0$ otherwise.
Adding $f_{r,g}$ with weight $\lambda_f=0.1$ yields $\tilde R_{r,g}=R_g+\lambda_f f_{r,g}$ and the branch-normalized advantage $A_{r,g}=(\tilde R_{r,g}-\mu_r)/(\sigma_r+\epsilon)$ with $\epsilon=10^{-4}$ (Eq.~(\ref{eq:branch-advantage})), where $\mu_r$ and $\sigma_r$ are the mean and standard deviation of $\{\tilde R_{r,g}\}_{g=1}^{G}$ within branch $r$.

\smallskip
\noindent{\textbf{Full GRPO objective.}}
With the branch-normalized advantages $\{A_{r,g}\}$, we update the shared multimodal policy $p_\theta$ using a token-averaged GRPO~\cite{shao2024deepseekmath} objective with KL regularization toward the frozen SFT reference policy $p_{\mathrm{ref}}$:
\begin{equation}
\begin{aligned}
\mathcal{L}_{\mathrm{GRPO}}(\theta)
&= -\frac{1}{KG}\sum_{r\in\mathcal{R}}\sum_{g=1}^{G}\frac{1}{|y_{r,g}|}
\sum_{t=1}^{|y_{r,g}|} m_{r,g,t} \\[-2pt]
&\quad\times\Big[\rho_{r,g,t}\, A_{r,g}
- \beta\,\widehat{D}_{\mathrm{KL},r,g,t}\Big],
\end{aligned}
\label{eq:supp-grpo}
\end{equation}
where $m_{r,g,t}\in\{0,1\}$ masks completion tokens, $\rho_{r,g,t}=\exp\big(\log p_\theta(y_{r,g,t}\mid x,r,y_{r,g,<t}) - \mathrm{sg}[\log p_\theta(y_{r,g,t}\mid x,r,y_{r,g,<t})]\big)$ is the on-policy importance ratio with stop-gradient operator $\mathrm{sg}[\cdot]$, $\beta$ is the KL coefficient, and $\widehat{D}_{\mathrm{KL},r,g,t}=\exp(\delta_{r,g,t})-\delta_{r,g,t}-1$ is the non-negative token-level KL estimator~\cite{shao2024deepseekmath} with $\delta_{r,g,t}=\log p_{\mathrm{ref}}(y_{r,g,t}\mid x,r,y_{r,g,<t})-\log p_\theta(y_{r,g,t}\mid x,r,y_{r,g,<t})$.

\subsection{Shared-Prefix Fan-Out Serving}
\label{sec:app-serving-method}

\noindent{\textbf{KV fan-out serving pipeline.}}
As noted in \cref{sec:serving-method}, issuing $K$ separate requests per video repeats visual encoding and multimodal prefill $K$ times.
We eliminate this redundancy by building \textbf{Shared-Prefix Fan-Out Serving} on top of vLLM~\cite{kwon2023vllm} (Fig.~\ref{fig:serving-schematic}(c)).
For each incoming video, the vision tower encodes the sampled frames once and caches the visual features, while the language backbone prefills the shared prefix $x$ once into read-only \mbox{PagedAttention} KV blocks.
The $K$ rubric branches $\{r\}_{r\in\mathcal{R}}$ then fan out in parallel: each branch reads the shared prefix blocks in place without copying, maintains a small private KV cache only for its rubric suffix $r$ and generated response $y_r$, and decodes concurrently under continuous batching.

\smallskip
\noindent{\textbf{Prefix statistics and equivalence verification.}}
Since all branches in Eq.~(\ref{eq:prr}) condition on the same multimodal prefix $x$, Shared-Prefix Fan-Out Serving is mathematically equivalent to standalone branch inference under greedy decoding, up to floating-point reduction order.
On the $500$ VideoScore-Bench-v2 test videos ($1{,}500$ rubric evaluations in total), the shared video tokens and common instruction prefix $x$ average $1{,}242$ tokens, making up $85.5\%$ of each branch input, while the rubric-specific suffix $r$ takes only the remaining $14.5\%$.
We verify that shared-prefix prompt construction matches standalone single-rubric inputs token for token across all $1{,}500$ cases, and that reusing the visual features and prefix KV cache reproduces identical greedy scores and full rationales on $1{,}500/1{,}500$ outputs.
Under batched BF16 execution at high concurrency, differences in kernel reduction order can occasionally nudge borderline logits by one unit in the last place (ULP), without changing aggregate evaluation accuracy.

\section{More about Experiments}
\label{sec:app-exp}

\subsection{Implementation Details and Hyperparameters}
\label{sec:app-hyperparams}

\noindent{\textbf{Training and evaluation convention.}}
For controlled comparisons across training recipes, we train every model with seed 42 and run all benchmark evaluations in \cref{sec:experiments} with inference seed 42 under a single unified evaluator.
Following the public VideoScore2 evaluation protocol~\cite{videoscore2}, both backbones are evaluated on in-domain and out-of-domain (OOD) benchmarks at $2$\,FPS with sampling temperature $0.7$. By contrast, the diagnostic probes in \cref{sec:diagnosis} use deterministic greedy decoding at $2$\,FPS, isolating model conditioning from sampling noise when measuring order drift and score-intervention shifts.

\begin{table}[t]
\centering
\caption{\textbf{SFT hyperparameters on Qwen2.5-VL-7B-Instruct and Qwen3.5-9B.}}
\label{tab:sft-config}
\begin{tabular}{lcc}
\toprule
Hyperparameter & Qwen2.5-VL-7B & Qwen3.5-9B \\
\midrule
Epochs & 2 & 2 \\
Global batch size & 64 & 64 \\
Learning rate & $5\times10^{-5}$ & $1\times10^{-5}$ \\
Video frame sampling & 2\,FPS & 2\,FPS \\
\bottomrule
\end{tabular}
\end{table}

\begin{table}[t]
\centering
\caption{\textbf{GRPO-based RL hyperparameters on Qwen2.5-VL-7B-Instruct and Qwen3.5-9B.}}
\label{tab:grpo-config}
\resizebox{\columnwidth}{!}{
\begin{tabular}{ll}
\toprule
Hyperparameter & Value \\
\midrule
Initialization & \videoprrsft \\
RL training records & 26,669 \\
Hardware & $4\times8$ NVIDIA H20 GPUs \\
Epochs / optimizer steps & 1 / 834 \\
Rollouts per rubric branch ($G$) & 8 \\
Logical video batch size & 32 \\
Learning rate & $2\times10^{-6}$ \\
KL regularization coefficient ($\beta$) & 0.04 \\
Maximum completion length & 640 tokens \\
Video frame sampling & 2\,FPS \\
Format reward weight ($\lambda_f$) & 0.1 \\
Advantage normalization & Per-branch over $G$ rollouts (Eq.~(\ref{eq:branch-advantage})) \\
\bottomrule
\end{tabular}}
\end{table}

\smallskip
\noindent{\textbf{Hyperparameters on Qwen2.5-VL-7B and Qwen3.5-9B.}}
Tables~\ref{tab:sft-config} and~\ref{tab:grpo-config} list the SFT and GRPO hyperparameters for Ours(7B) on Qwen2.5-VL-7B-Instruct~\cite{bai2025qwen25vl} and Ours(9B) on Qwen3.5-9B~\cite{qwen35}.
To keep \cref{tab:main} strictly comparable, the serial GRPO baselines (VideoScore2~(Reproduce), \fixed, and \rmix) start from their respective SFT checkpoints and train on the same $26{,}669$ RL samples for one epoch, using $G=8$ rollouts and the graded joint reward in Eq.~(\ref{eq:supp-joint-reward}).
Both backbones likewise share the same RL split, rollout group size ($G=8$), completion budget, learning rate, KL weight ($\beta=0.04$), and reward function. On Qwen3.5-9B, we additionally freeze the vision encoder and run DeepSpeed ZeRO-2 with non-overlapping BF16 gradient reductions to maintain numerical stability.

\subsection{Benchmarks, Evaluation Metrics, and Baseline Protocols}
\label{sec:app-benchmarks}

\noindent{\textbf{Training dataset.}}
VideoFeedback2~\cite{videoscore2} contains $26{,}634$ generated videos annotated with 1--5 human ratings and rationales along three evaluation rubrics: \emph{Visual Quality} ($V$), \emph{Text-to-Video Alignment} ($A$), and \emph{Physical Consistency} ($P$).
Following the official release, SFT uses the $26{,}634$ CoT-annotated records (one per video), while RL uses the official $26{,}669$-record split over the same $26{,}634$ videos (keeping the $35$ duplicate entries in the released split as-is to match~\cite{videoscore2}).

\smallskip
\noindent{\textbf{In-domain benchmark and metrics.}}
VideoScore-Bench-v2~\cite{videoscore2} provides $500$ held-out generated videos with integer human ratings $s_r^\star \in \{1,\dots,5\}$ across $r\in\{V,A,P\}$.
Following~\cite{videoscore2}, we compute a continuous expected score $\tilde s_r = \sum_{k=1}^{5} k \cdot p_r(k)$ for each rubric $r$, where $p_r(k)$ is the softmax probability renormalized over the five digit tokens \texttt{"1"}--\texttt{"5"} at the final answer's score-token position, and round it to an integer prediction $\hat s_r = \mathrm{clip}(\mathrm{round}(\tilde s_r), 1, 5)$.
For each rubric and their unweighted macro-average, we report exact Accuracy $\Pr[\hat s_r = s_r^\star]$, Relaxed Accuracy $\Pr[|\hat s_r - s_r^\star| \le 1]$, and Pearson Linear Correlation Coefficient (PLCC) between unrounded $\tilde s_r$ and $s_r^\star$ (all scaled by $100$).
For the commercial MLLM baseline GPT-6-Astra[High]~\cite{openai2026gpt6astra} in \cref{tab:published}, we query the official API with high reasoning effort at $2$\,FPS (longest side capped at $1{,}024$\,px) using the zero-shot prompt from~\cite{videoscore2}.

\smallskip
\noindent{\textbf{Out-of-domain benchmarks and metrics.}}
On the four OOD benchmarks adopted in~\cite{videoscore2}, all predictions are derived from the same continuous rubric scores $\{\tilde s_r\}_{r\in\{V,A,P\}}$, and we report each benchmark metric together with their unweighted OOD Average:
\begin{itemize}
    \item \emph{VideoGen-RewardBench}~\cite{li2025videoreward} ($4{,}691$ videos; $25{,}234$ pairs): pairwise Overall preference accuracy with ties, comparing $\sum_{r\in\{V,A,P\}}\tilde s_r$ between the two videos and predicting a tie when their absolute difference is at most $0.001$.
    \item \emph{T2VQA-DB}~\cite{kou2024t2vqa} ($2{,}001$ videos; $1{,}822$ preference pairs): pairwise preference accuracy with ties ($0.001$ threshold) using the three-rubric mean $\frac{1}{3}\sum_{r\in\{V,A,P\}}\tilde s_r$.
    \item \emph{MJ-Bench-Video}~\cite{tong2025mjvideo} ($2{,}170$ videos): pointwise Overall accuracy on its ternary $\{0,1,2\}$ scale; following~\cite{videoscore2}, we take $\bar s = \lfloor(\hat s_V+\hat s_A+\hat s_P)/3\rfloor$ and map $1\mapsto 0$, $\{2,3\}\mapsto 1$, and $\{4,5\}\mapsto 2$.
    \item \emph{VideoPhy2-test}~\cite{bansal2025videophy2} ($3{,}396$ videos): unweighted average of semantic alignment Accuracy ($\hat s_A$ vs.\ semantic label) and physical commonsense Accuracy ($\hat s_P$ vs.\ physical label) on $\{1,\dots,5\}$.
\end{itemize}

\smallskip
\noindent{\textbf{Re-evaluation of open-weight OOD baselines.}}
Three recent open-weight baselines (GT-SVJ~\cite{shekhar2026gtsvj}, SG-PVR~\cite{kim2026sgpvr}, and PhyProbe~\cite{ku2026phyprobe}) each evaluate on only one of the four OOD benchmarks in their original papers.
To fill in the missing entries for \cref{tab:published-ood}, we run each released checkpoint across all four benchmarks using its official inference code.
Because their raw scores fall on very different numerical scales, applying VideoScore2's fixed binning and tie rules directly (\emph{Fixed} in Table~\ref{tab:external-threshold}) puts them at an unfair disadvantage. In addition, PhyProbe~\cite{ku2026phyprobe} neither releases its benchmark evaluation code nor specifies the exact ``w/ tie'' formula behind its reported $64.10$ on VideoGen (applying its stated 20th-percentile tie rule under standard three-way evaluation gives $49.81$).
To avoid understating these baselines, we sweep tie thresholds and score cutoffs on each test set and report their best achievable numbers as upper bounds (\emph{Optimal ($^\ddagger$)}), whereas \videoprr uses the fixed rules of~\cite{videoscore2} throughout without threshold tuning.

\begin{table}[t]
\centering
\caption{\textbf{OOD re-evaluation of open-weight baselines.} \emph{Report} lists numbers from the original papers (``--'' marks unreported benchmarks), and the remaining rows come from our unified evaluator (best unified-evaluator results in \textbf{bold}). \cref{tab:published-ood} cites the test-set-optimal upper bounds ($^\ddagger$) for external baselines, whereas \videoprr uses fixed rules only.}
\label{tab:external-threshold}
\resizebox{\columnwidth}{!}{
\begin{tabular}{llccccc}
\toprule
Method & Mapping Rule & Avg. & VideoGen & T2VQA & MJ-Bench & VideoPhy2 \\
\midrule
\multirow{3}{*}{GT-SVJ~\cite{shekhar2026gtsvj}} & Report & -- & 57.01 & -- & -- & -- \\
 & Fixed & 43.58 & 55.38 & 57.35 & 40.37 & 21.23 \\
 & Optimal ($^\ddagger$) & 52.56 & 56.53 & 63.45 & 61.24 & 29.00 \\
\midrule
\multirow{3}{*}{SG-PVR~\cite{kim2026sgpvr}} & Report & -- & -- & -- & 68.20 & -- \\
 & Fixed & 44.65 & 48.04 & 31.56 & 64.84 & 34.17 \\
 & Optimal ($^\ddagger$) & 49.37 & 48.04 & 47.86 & 64.84 & 36.76 \\
\midrule
\multirow{4}{*}{PhyProbe~\cite{ku2026phyprobe}} & Report & -- & 64.10 & -- & -- & -- \\
 & Fixed & 46.64 & 52.68 & 52.03 & 54.19 & 27.66 \\
 & 20th-pct.\ tie & 45.93 & 49.81 & 52.03 & 54.19 & 27.66 \\
 & Optimal ($^\ddagger$) & 51.76 & 54.18 & 61.03 & 61.98 & 29.83 \\
\midrule
\rowcolor{lightgreen}
Ours(7B) & Fixed & 54.49 & 59.64 & 54.23 & 69.40 & 34.67 \\
\rowcolor{lightgreen}
Ours(9B) & Fixed & \best{58.56} & \best{61.51} & \best{63.56} & \best{71.98} & \best{37.18} \\
\bottomrule
\end{tabular}}
\end{table}

\subsection{Additional Diagnostic Results on Serial Rubric Reasoning}
\label{sec:app-diagnosis}

\begin{table}[t]
\centering
\caption{\textbf{Per-rubric OrderRange and drift rate} across all six permutations on \fixed and \rmix ($500$ VideoScore-Bench-v2 test videos).}
\label{tab:order-dim}
\resizebox{\columnwidth}{!}{
\begin{tabular}{lcccc}
\toprule
& \multicolumn{2}{c}{OrderRange} & \multicolumn{2}{c}{Drift Rate (\%)} \\
\cmidrule(lr){2-3}\cmidrule(lr){4-5}
Rubric & \fixed & \rmix & \fixed & \rmix \\
\midrule
Visual Quality & 0.300 & 0.892 & 28.0\% & 76.6\% \\
Alignment & 0.674 & 1.046 & 56.6\% & 83.2\% \\
Physics & 0.848 & 1.180 & 68.0\% & 87.6\% \\
\midrule
Macro Avg. & 0.607 & 1.039 & 50.9\% & 82.5\% \\
All (any rubric) & -- & -- & 83.8\% & 97.6\% \\
\bottomrule
\end{tabular}}
\end{table}

\begin{table}[t]
\centering
\caption{\textbf{Per-position rubric accuracy (\%)} when each rubric is evaluated at position 1, 2, or 3 across the six permutations.}
\label{tab:position}
\resizebox{\columnwidth}{!}{
\begin{tabular}{llcccc}
\toprule
Model & Rubric & Pos.\ 1 & Pos.\ 2 & Pos.\ 3 & Max Gap \\
\midrule
\multirow{3}{*}{\fixed}
& Visual Quality & 48.8 & 49.3 & 48.6 & 0.7 \\
& Alignment & 43.7 & 42.9 & 43.9 & 1.0 \\
& Physics & 37.6 & 38.7 & 39.8 & 2.2 \\
\midrule
\multirow{3}{*}{\rmix}
& Visual Quality & 47.5 & 47.3 & 45.9 & 1.6 \\
& Alignment & 41.2 & 44.2 & 43.8 & 3.0 \\
& Physics & 45.2 & 37.9 & 40.3 & 7.3 \\
\bottomrule
\end{tabular}}
\end{table}

\begin{table*}[t]
\centering
\caption{\textbf{Per-rubric in-domain results on VideoScore-Bench-v2} across all training recipes on Qwen2.5-VL-7B (complementing \cref{tab:main}).}
\label{tab:id-detailed}
\resizebox{\textwidth}{!}{
\begin{tabular}{llcccccccccccc}
\toprule
& & \multicolumn{4}{c}{Accuracy $\uparrow$} & \multicolumn{4}{c}{Relaxed Accuracy $\uparrow$} & \multicolumn{4}{c}{PLCC $\uparrow$} \\
\cmidrule(lr){3-6}\cmidrule(lr){7-10}\cmidrule(lr){11-14}
Stage & Method & Visual & Align & Phy & Avg & Visual & Align & Phy & Avg & Visual & Align & Phy & Avg \\
\midrule
\multirow{4}{*}{SFT}
  & VideoScore2 (Reproduce) & 43.60 & 41.40 & 36.60 & 40.53 & 90.20 & 85.80 & 82.80 & 86.27 & 55.88 & 53.25 & 45.48 & 51.54 \\
& \fixed & 44.60 & \best{45.80} & \best{37.40} & 42.60 & 88.80 & 88.00 & 84.40 & 87.07 & 56.46 & \best{60.70} & 49.44 & 55.53 \\
& \rmix & 42.80 & 40.20 & 35.80 & 39.60 & 90.80 & 87.00 & 85.40 & 87.73 & 56.45 & 56.79 & 47.47 & 53.57 \\
& \cellcolor{lightgreen}\videoprrsft & \cellcolor{lightgreen}\best{48.40} & \cellcolor{lightgreen}44.60 & \cellcolor{lightgreen}\best{37.40} & \cellcolor{lightgreen}\best{43.47} & \cellcolor{lightgreen}\best{91.80} & \cellcolor{lightgreen}\best{88.40} & \cellcolor{lightgreen}\best{88.60} & \cellcolor{lightgreen}\best{89.60} & \cellcolor{lightgreen}\best{62.58} & \cellcolor{lightgreen}59.75 & \cellcolor{lightgreen}\best{52.69} & \cellcolor{lightgreen}\best{58.34} \\
\midrule
\multirow{4}{*}{GRPO}
  & VideoScore2 (Reproduce) & 44.40 & 44.00 & 41.40 & 43.27 & 92.20 & 92.00 & 91.00 & 91.73 & 63.33 & 64.48 & 57.32 & 61.71 \\
& \fixed & 46.60 & 46.40 & 41.60 & 44.87 & 93.00 & 91.80 & 90.60 & 91.80 & 68.49 & 67.28 & 59.80 & 65.19 \\
& \rmix & 51.00 & 48.00 & 41.20 & 46.73 & 93.80 & \best{93.60} & 90.60 & 92.67 & \best{69.69} & \best{70.00} & 61.99 & \best{67.23} \\
& \cellcolor{lightgreen}\videoprrgrpo & \cellcolor{lightgreen}\best{52.40} & \cellcolor{lightgreen}\best{48.40} & \cellcolor{lightgreen}\best{49.00} & \cellcolor{lightgreen}\best{49.93} & \cellcolor{lightgreen}\best{94.20} & \cellcolor{lightgreen}93.00 & \cellcolor{lightgreen}\best{91.60} & \cellcolor{lightgreen}\best{92.93} & \cellcolor{lightgreen}68.83 & \cellcolor{lightgreen}67.25 & \cellcolor{lightgreen}\best{64.36} & \cellcolor{lightgreen}66.81 \\
\bottomrule
\end{tabular}}
\end{table*}

\noindent{\textbf{Six-order and per-position results on \fixed and \rmix.}}
Tables~\ref{tab:order-dim} and~\ref{tab:position} report the full six-order greedy evaluation ($3{,}000$ generations per model over the $500$ VideoScore-Bench-v2 test videos) discussed in \cref{sec:diagnosis-probes}. Here, \rmix splits the $26{,}634$ score-stripped, block-structured SFT records evenly across all six rubric permutations ($4{,}439$ records per order).
Rather than making predictions order-invariant, training across all permutations (\rmix) actually widens cross-order variation relative to the fixed-order control (\fixed) in Table~\ref{tab:order-dim}: both $\mathrm{OrderRange}$ and drift rate rise on every rubric, pushing Macro $\mathrm{OrderRange}$ from $0.607$ to $1.039$ and the share of videos with at least one score change from $83.8\%$ to $97.6\%$.
Table~\ref{tab:position} breaks down rubric accuracy by evaluation position across the six orders. Under \rmix, Physics is noticeably sensitive to where it appears in the chain, reaching $45.2\%$ when evaluated first (with no prior rubric history) but dropping to $37.9\%$ and $40.3\%$ at positions~2 and~3.

\subsection{Additional Ablation Results}
\label{sec:app-ablations}

\noindent{\textbf{Per-rubric in-domain breakdown across training recipes.}}
Table~\ref{tab:id-detailed} provides the per-rubric breakdown of Accuracy, Relaxed Accuracy, and PLCC on Qwen2.5-VL-7B corresponding to \cref{tab:main}.
In serial GRPO, Physics is decoded last in the canonical $V\!\rightarrow\!A\!\rightarrow\!P$ chain and stalls at $41.20$--$41.60$ Accuracy across VideoScore2~(Reproduce), \fixed, and \rmix. Isolating the rubric branches in \videoprrgrpo raises Physics Accuracy to $49.00$ ($+7.40$ above the strongest serial GRPO variant), alongside the highest Visual ($52.40$) and Alignment ($48.40$) Accuracy.

\begin{figure}[t]
    \centering
    \includegraphics[width=\columnwidth]{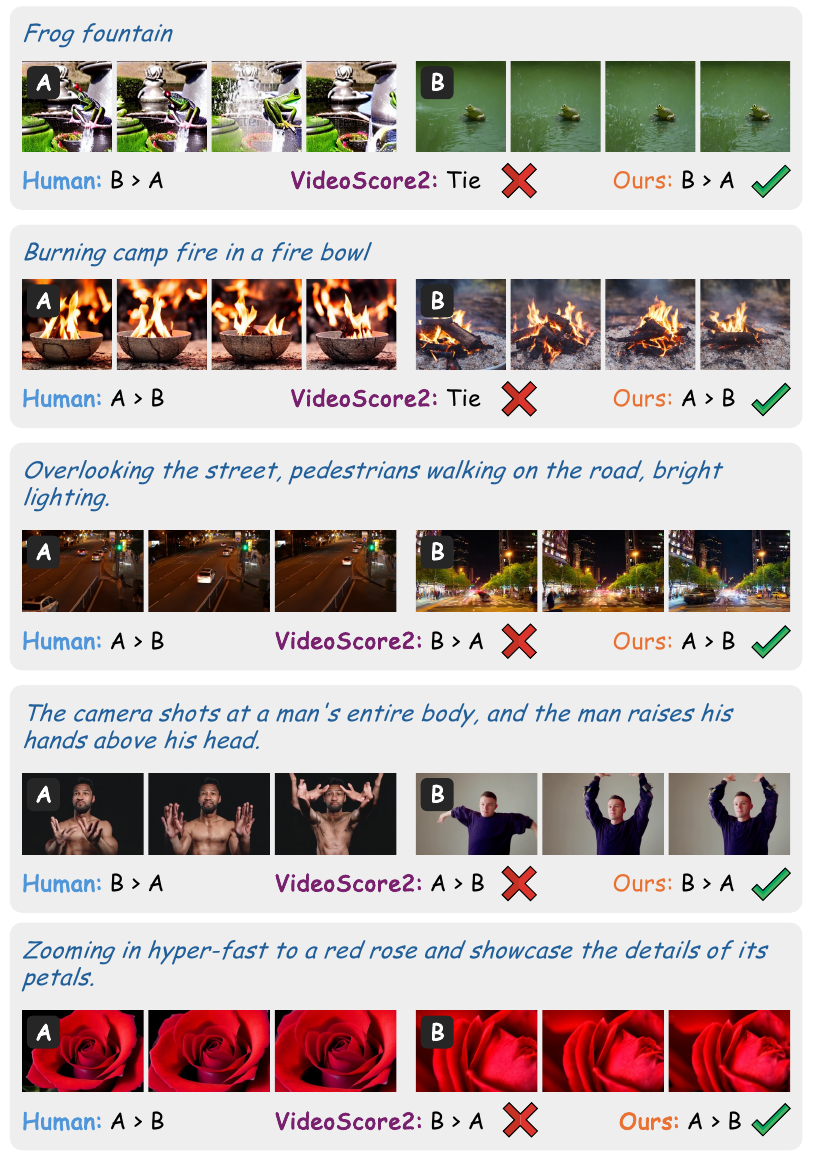}
    \caption{\textbf{More OOD pairwise preference cases} on T2VQA-DB~\cite{kou2024t2vqa} (top two) and VideoGen-RewardBench~\cite{li2025videoreward} (bottom three). VideoScore2~\cite{videoscore2} predicts ties or flips the order, whereas \videoprr agrees with human judgments.}
    \label{fig:supp-case-2}
\end{figure}

\subsection{Additional Qualitative Analysis}
\label{sec:app-qualitative}

\noindent{\textbf{More OOD pairwise ranking cases.}}
Fig.~\ref{fig:supp-case-2} shows additional OOD pairwise ranking examples supplementing \cref{sec:qualitative} (\cref{fig:case-comparison-2}), with two pairs from T2VQA-DB~\cite{kou2024t2vqa} (top) and three from VideoGen-RewardBench~\cite{li2025videoreward} (bottom).
Whether the preference hinges on object details (\eg, flames inside a \emph{fire bowl} rather than on bare logs), human action following (\emph{raising hands above the head}), or fast camera motion (\emph{zooming in to a red rose}), \videoprr aligns with human judgments while VideoScore2~\cite{videoscore2} either calls a tie or picks the worse video.

\section{More Discussions}
\label{sec:app-lim}

\noindent{\textbf{Serving throughput at larger batch sizes and multi-GPU scaling.}}
In \cref{sec:serving-exp} (\cref{fig:serving}), we benchmark serving throughput over $1\text{--}16$ in-flight videos on a single GPU.
If concurrency is pushed much further on one GPU, \videoprr hits the single-GPU throughput ceiling sooner than a serial pipeline, since $B$ in-flight videos already correspond to $B\times K$ active decoding branches rather than $B$ single chains.
This behavior is expected and does not affect our conclusions: saturating sooner reflects that \videoprr already keeps the GPU near full utilization at moderate concurrency and low latency, whereas a serial pipeline must queue many more videos (at the cost of much higher latency) to approach a similar single-GPU ceiling.
In practice, once one GPU nears saturation, deployments scale out across multiple GPUs, where \videoprr's $K$ decoupled branches also lend themselves naturally to cross-device parallelism as either the GPU count or the rubric count $K$ grows.

\smallskip
\noindent{\textbf{Reward design and lightweight rubric specialization.}}
In this work, we keep the uniform graded joint reward in Eq.~(\ref{eq:supp-joint-reward}) for a direct comparison with existing serial rubric reasoning pipelines~\cite{videoscore2}.
Still, folding all rubrics with equal weight into a single scalar reward gives relatively coarse credit assignment across rubrics of varying difficulty, and all branches currently share the full set of model weights.
A natural next step is to pair rubric-aware reward shaping with lightweight per-rubric adapters (\eg, low-rank branch heads on top of the shared vision--language backbone), giving each rubric dedicated capacity without sacrificing shared-prefix serving efficiency.

\end{document}